\documentclass[a4paper, 10pt, twocolumn, twoside]{article}

\usepackage{ISARC}
\usepackage{booktabs}
\hypersetup{
  hidelinks,
  pdftitle={DebrisBench: Evaluating and Improving Robotic Grasping and Sorting of Construction and Demolition Waste},
  pdfauthor={Jiuyi Xu, Meida Chen, Yuhai Wang, Yang Ye, Yangming Shi}}

\begin{document}

\linespread{0.5}

\title{DebrisBench: Evaluating and Improving Robotic Grasping and\\Sorting of Construction and Demolition Waste}

\author{Jiuyi Xu$^1$, Meida Chen$^2$, Yuhai Wang$^3$, Yang Ye$^3$ and Yangming Shi$^1$}

\affiliation{
$^1$Colorado School of Mines, Golden, USA\\
$^2$USC Institute for Creative Technologies, Los Angeles, USA\\
$^3$Northeastern University, Boston, USA
}

\maketitle
\thispagestyle{fancy}
\pagestyle{fancy}

\begin{abstract}
Construction and demolition waste is one of the largest waste streams, yet on-site sorting remains largely manual.
To automate it, a robot must grasp irregular pieces from heaps and recognize their materials.
Most sorting robots operate on conveyor belts in recycling plants, and off-the-shelf grasp planners and vision-language models have rarely been evaluated on debris heaps.
To bridge this knowledge gap, we propose DebrisBench, which measures grasping of tabletop-scale debris in 1{,}400 held-out simulated scenes, recognition on real photographs, and sorting by injecting measured recognition errors into simulation.
On DebrisBench, zero-shot vision-language models reach at most 77.5\% accuracy on single pieces and 66.4\% in piles.
Grasp planners that clear nearly every regular object clear at most 69.6\% of the debris if trained on household objects and 88.1\% if geometric, while a top-down grasp oracle clears 96.8\%.
Therefore, we propose a method that gives a depth-only planner a memory of failed attempts and a network trained in simulation to predict which grasps will succeed, and lets it infer its pad friction and hand-eye calibration error from its grasps.
The memory raises its clearance rate from 84.8\% to 94.3\% and the network to 95.6\%.
Rejecting grasps likely to fail, it clears 90.9\% with 98\% grasp success.
Where dust, miscalibration, an uneven floor and non-convex pieces combine, inferring both raises the success rate of accepted grasps from 65\% to 92\%.
On a real Franka Research 3 arm, the proposed method cleared 83 of 84 pieces.
Code is available at \url{https://github.com/jiuyixu25/DebrisBench}.
\end{abstract}

\begin{keywords}
Construction and demolition waste; Robotic grasping; Waste sorting; Benchmark
\end{keywords}

\section{Introduction}
\label{sec:intro}

Construction and demolition (C\&D) waste is one of the largest waste streams~\cite{epa2020cdd}, and how well it is separated by material determines how much can be recycled.
Separation is increasingly automated in recycling plants, where robots have picked from conveyor belts for over a decade~\cite{lukka2014zenrobotics, ku2021grasping, prasad2025recodewaste}. On site, debris lies in heaps of broken concrete and brick, timber offcuts, rebar and pipe ends and tile shards, and clearing and sorting it remains largely manual despite first robot prototypes~\cite{wang2020onsite, chen2022robot}.

Recently, off-the-shelf models make it possible to assemble a pick-and-sort pipeline without task-specific training: grasp planners trained in simulation on household objects~\cite{sundermeyer2021contact, breyer2021vgn}, and vision-language models that classify images zero-shot~\cite{radford2021clip, tschannen2025siglip2}.
However, whether such a pipeline generalizes to debris has to be evaluated, and evaluation with real debris is expensive, slow and hard to reproduce.
Simulation provides scale and reproducibility~\cite{li2025simpler, dodampegama2026digital}, but rendered textures typically lack the dust, moisture and wear that make real materials hard to distinguish~\cite{xu2025genvision}.

To this end, we propose DebrisBench, which both evaluates and improves robotic grasping and sorting of C\&D waste.
Its benchmark evaluates each part of the task where it can be measured reliably: grasping in simulation~\cite{todorov2012mujoco}, on debris of six material classes in 1{,}400 held-out scenes with an oracle that measures how much of each pile the gripper can clear, material recognition on photographs of real debris~\cite{demetriou2024codd, jaiswal2027lcdw, samarasekara2025conveyor}, and sorting by injecting the measured recognition errors into the simulation.
On this benchmark, grasp planners trained on household objects clear at most 69.6\% of the debris and geometric planners 88.1\%, whereas the oracle clears 96.8\%, and zero-shot vision-language models reach at most 77.5\% accuracy.
Its method gives a depth-only planner a memory of failed attempts and a grasp success predictor trained on simulated trials, and lets it infer its pad friction and hand-eye calibration error from its own grasps.
Our method raises the clearance rate from 84.8\% to 95.6\% and transfers to a real robot arm.
Our contributions are as follows:
\begin{itemize}[nosep,leftmargin=*]
\item The DebrisBench benchmark and evaluation setup.
\item An evaluation of grasp planners and of zero- and few-shot material recognition.
\item A method that improves a depth-only planner.
\item Real-robot experiments with real debris.
\end{itemize}

\section{Related work}
\label{sec:related}

\paragraph{Robotic sorting of C\&D waste.}
Robots have sorted C\&D waste on conveyor belts in recycling plants for over a decade~\cite{lukka2014zenrobotics}, and research in this area has focused on detecting grasps in cluttered waste streams~\cite{ku2021grasping, prasad2025recodewaste}.
On construction sites, mobile robots have been developed to collect small residues~\cite{wang2020onsite} and to patrol a site and pick up waste items~\cite{chen2022robot}.
Each of these systems was evaluated on its own hardware with its own waste, so their results cannot be compared, and none reports how much of a debris heap a robot can clear.
Simulation has so far been used to build a digital twin of a conveyor sorting cell~\cite{dodampegama2026digital}.
A reproducible benchmark for clearing and sorting debris heaps has been missing.

\paragraph{Material recognition.}
Image datasets with material labels have been collected in sorting plants~\cite{prasad2025recodewaste, demetriou2024codd} and at uncontrolled piles~\cite{jaiswal2027lcdw}, and detectors and segmentation models are trained on them for a fixed set of classes.
Vision-language models promise recognition without such training: they classify images zero-shot~\cite{radford2021clip, tschannen2025siglip2}, and a classifier can be fitted on their features from a few labeled examples.
For C\&D waste, they have been evaluated on the resin types of plastics, where 70\% zero-shot and 85\% few-shot accuracy were reported~\cite{ranjbar2025zeroshot}, but to our knowledge not on mixed debris.
On construction sites, recognition has addressed other targets, such as hazardous objects in egocentric images~\cite{liu2025egocentric}, and synthetic images help to train such models but are limited by the domain gap to real images~\cite{xu2025genvision}.
These studies evaluate recognition on images alone. 
How its errors affect the purity of the sorted material has not been measured.

\paragraph{Grasping in clutter.}
Learned planners predict six-degree-of-freedom grasps from depth~\cite{sundermeyer2021contact, breyer2021vgn}.
They are trained in simulation on meshes of household objects and evaluated on such objects, on recorded scenes~\cite{fang2020graspnet} or in clutter-removal experiments~\cite{breyer2021vgn}, which our experiments follow.
Irregular construction materials have been handled at a larger scale, where an autonomous excavator built dry-stone walls from found stones~\cite{johns2023drystone}, but to our knowledge no grasping benchmark contains the fractured, elongated and flat pieces of a debris heap.
Ranking candidate grasps with a network on a gripper-frame depth image goes back to Dex-Net~\cite{mahler2017dexnet}, which labels grasps on single objects with an analytic robustness metric.
Our predictor is of this kind, but it is trained on the outcomes of simulated grasp trials in piles.
To adapt to conditions that a depth image does not show, our planner builds on online system identification~\cite{yu2017preparing} and touch-based localization~\cite{petrovskaya2011touch}.

\section{DebrisBench}
\label{sec:bench}

\begin{figure*}[tb]
\centering
\includegraphics[width=\textwidth]{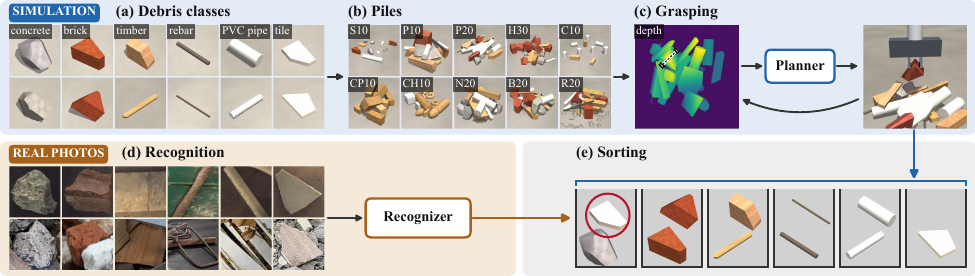}
\caption{Overview of DebrisBench: grasping in simulation, recognition on real photographs, and sorting.}
\label{fig:overview}
\end{figure*}

DebrisBench evaluates each part of the task where it can be measured reliably, as shown in Figure~\ref{fig:overview}.
Grasping is evaluated in simulation: it needs thousands of repeatable piles, and its outcome is controlled by geometry and contact, which a rigid-body simulator models up to its contact parameters.
Material recognition is evaluated on photographs of real debris, which carry the dust, dirt and weathering that rendering lacks.
Sorting combines the two: the recognition errors measured on the photographs are injected into the simulated episodes.

\subsection{Debris classes}

The benchmark generates six classes of debris shown in Figure~\ref{fig:overview}a, each from a simple procedural model of how the material fractures or is cut: broken-off polytopes of concrete (4--9~cm long), bricks cut by one to three planes (9--13~cm), sawn timber offcuts and laths (9--29~cm), reinforcement bars (11--33~cm), PVC pipes (9--27~cm) and flat tile shards (5--12~cm).
Sizes are chosen for a tabletop arm with an 80~mm gripper. 
Every object is narrower than the gripper stroke in at least one direction.
Each class has the density of its material (500 to 7{,}850~kg/m$^3$) and tabulated friction coefficients against the rubber pads of the gripper (0.6 to 0.9) and against debris and floor (0.35 to 0.8).

\subsection{Piles and tiers}

A pile is generated the way debris accumulates on a floor: objects are dropped in small batches into an open container, the container is removed, and the pile settles. 
Objects that roll out of the 60~cm square workspace are discarded.
Four tiers contain debris shown in Figure~\ref{fig:overview}b. 
S10 places ten pieces flat without overlap, isolating grasping from clutter. 
P10 and P20 are piles of ten and twenty pieces from a 30~cm container, and H30 a heap of thirty from a 22~cm one, with long pieces leaning on it.
Three control tiers contain what learned grasp planners are trained and tested on: regular blocks and cans 3 to 5~cm wide, ten singulated (C10) or piled like P10 (CP10), and piles of ten of the forty household test objects of~\cite{breyer2021vgn} (CH10), shapes not produced by our generators.
Further sets of piles of twenty each relax one simplification of P20.
In N20, all bars and pipes and half of the timber and concrete pieces are rigid compounds of convex parts (bent bars, pipes with an elbow or a tee, timber nailed crosswise, concrete with protruding rebar).
In B20, every concrete piece is replaced, at equal volume, by one of fifty laser-scanned stones of railway ballast~\cite{suhr2020ballast}, decomposed into convex parts. 
Its counterpart B20g keeps the generated pieces.
In R20, the floor is uneven, strewn with 120 fixed lumps 2 to 5~cm across and up to 14~mm high.
In D20, the pads are dusty: their friction is scaled by a factor drawn per scene between 0.25 and 1, unknown to the planners. 
In V20, the factor is drawn per piece.
In E20, the hand-eye calibration is perturbed by up to 10~mm in the plane, 6~mm in height and 1.5$^\circ$ in yaw. 
Its piles form twenty sites of five, which one robot clears in turn, each with its own error, unknown to the planners.
X20 combines four of them: the pieces of N20 on the floor of R20, and for each of its twenty sites one dust factor and one calibration error.
Planners, predictor and inferences, with all their hyperparameters, were fixed on development scenes (450 per tier, up to 350 per further set, among them earlier test sets retired during development). 
The 100 test scenes of each tier and set were generated from other seeds, and every planner was run on them once, with a budget of three attempts per object (two for CGN and VGN), truncated for smaller budgets.

\subsection{Clearing episodes and oracle}
\label{sec:execution}

The robot is a free-floating parallel-jaw gripper, as is common in clutter-removal benchmarks~\cite{breyer2021vgn}, modeled on the Franka Hand: 80~mm stroke, 70~N grasping force, 18~mm rubber pads at the fingertips, and a 205~mm body that collides with tall neighboring objects.
A grasp is a pose and an opening width: the open gripper starts at a pre-grasp pose 10~cm back along the approach axis (the attempt fails if it collides there), approaches in a guarded move (25~N threshold), closes, lifts by 25~cm and moves sideways to test grasp stability, as shown in Figure~\ref{fig:overview}c.
Objects still grasped are removed, as if dropped into a bin, and the pile settles.
Planners receive depth images from an overhead camera at 0.95~m, an oblique one or six in a ring, with noise growing quadratically with range (1.3~mm at 0.95~m) and missing depth at edges. Ground-truth instance masks come from the renderer. Color is not used.
The simulator is MuJoCo~\cite{todorov2012mujoco} (2~ms step, elliptic friction cones).

An attempt succeeds if an object is held between the pads at the end. It fails by a collision at the pre-grasp pose, an empty grasp or a slip (an approach stopped by premature contact closes where it stopped).
An episode ends when the workspace is empty, when the planner proposes no grasp, or after twice as many attempts as objects (two attempts per object). A grasp that has just failed is not tried again until another succeeds.
Unlike the standard setup~\cite{breyer2021vgn}, an episode does not end after consecutive failures, which would reduce the clearance rate of the depth-only planner from 85\% to 62\%.
The \emph{clearance rate} is the fraction of objects in a scene that are lifted out (one pushed out of the workspace does not count), averaged over scenes, and the \emph{grasp success rate} (GSR) the fraction of all attempts that succeed. Attempts per cleared object measure effort. Differences are given in percentage points.

The achievable clearance is measured by an oracle with privileged knowledge of the shape and pose of every piece: it enumerates grasps across the middle and the ends of each piece in twelve closing directions and tries them in the simulator with the execution and success criterion of a planner, restoring the simulator state after each failed attempt. When none lifts a remaining piece, it tries the proposals of the depth-only planner, and ends the episode when these also fail.
One variant searches top-down grasps only, as the geometric planners below do, and one approach directions tilted up to 60$^\circ$ from the vertical.

\subsection{Recognition and sorting}
\label{sec:sorting}

Recognition is evaluated on object crops shown in Figure~\ref{fig:overview}d from the test splits of three public datasets: CODD~\cite{demetriou2024codd}, debris photographed as received from a recycling facility, and LCDW~\cite{jaiswal2027lcdw}, objects annotated in photographs of uncontrolled piles, both in ten classes, and a conveyor set~\cite{samarasekara2025conveyor} with cleaner samples of five classes, among them reinforcement bar.
Two six-class sets match the benchmark classes: single pieces, from five classes of CODD and the bars of the conveyor set, and piles, from five classes of LCDW and the same bars.

For sorting shown in Figure~\ref{fig:overview}e, a perception error model links recognition to grasping: in a simulated episode, every successful lift is paired with a test crop drawn at random from the class of the grasped object, and everything lifted goes to the bin of the class that the recognizer predicts for the crop.
The \emph{recovery} is the fraction of all objects in the scene that end in the bin of their class, the \emph{purity} the fraction of binned objects in the correct bin. Lifts on which the recognizer abstains go to a residue bin, which lowers the recovery but not the purity.

\section{Proposed method}
\label{sec:method}

\begin{figure*}[tb]
\centering
\includegraphics[width=\textwidth]{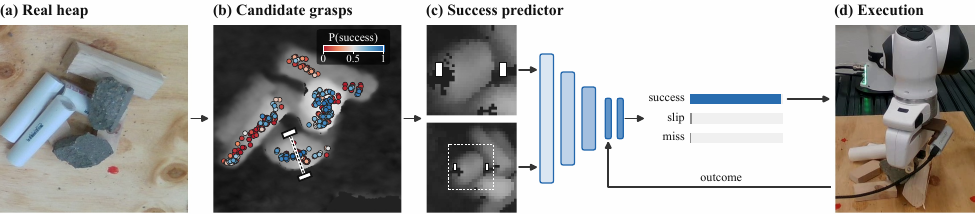}
\caption{The proposed method on a real heap, from candidate grasps to execution and feedback.}
\label{fig:approach}
\end{figure*}
  
The proposed method clears a debris pile from depth images alone, without a segmentation model, as shown in Figure~\ref{fig:approach}.
It starts from a depth-only geometric planner (Section~\ref{sec:base}) and adds three components: a memory of failed attempts (Section~\ref{sec:memory}), a network that predicts which candidate grasps will succeed (Section~\ref{sec:foresight}), and Bayesian inference of two parameters that a depth image does not show, the pad friction and the hand-eye calibration error (Section~\ref{sec:inference}).
The network is trained on simulated grasp trials on the benchmark's piles (Section~\ref{sec:training}).

\subsection{Depth-only planner}
\label{sec:base}

\emph{TD-D} (top-down, depth only) is a geometric planner that needs nothing but one overhead depth image. 
From it the planner builds a height map and detects ridges that fit between the open fingers and run across the whole width of a finger, with free space on either side for a finger to descend.
It ranks these candidates by a hand-crafted score that rewards deep finger engagement, an opening well within the stroke and height in the pile, proposes the forty best, and targets the fingertips 6~mm below the estimated support surface of the piece, so that the guarded move stops them on it.

On development scenes, TD-D repeatedly targeted pieces on which it had just failed, and its score was a poor predictor of grasp success.
The next two components give it a remedy for each.

\subsection{Memory of failed attempts}
\label{sec:memory}

A memory records where attempts have failed during an episode: candidates are tried in ascending order of the number of failed attempts within 5~cm of them, with ties broken by the planner's ranking.
The rule needs no training and can be combined with any planner. 
With it TD-D becomes \emph{TD-D+M} (M for memory).

\subsection{Grasp success prediction}
\label{sec:foresight}

A small network, the predictor, estimates the probability that a candidate grasp succeeds, as shown in Figure~\ref{fig:approach}c.
With it the planner no longer relies on the hand-crafted score: in \emph{TD-D+F} (F for foresight) every ridge that fits between the fingers is a candidate, at every depth (the 2{,}000 best by that score where there are more, shown in Figure~\ref{fig:approach}b), and the one with the highest predicted success is executed. 
The memory is not used.

The network takes the same input as TD-D: the height map around the grasp is resampled in the gripper frame, with the closing direction along one image axis and heights relative to the fingertip target, in a fine crop at 4~mm per cell over 12.8~cm and a coarse one at 8~mm over 25.6~cm, so that it covers the gaps beside the piece as well as the neighboring objects that the gripper body may contact.
Seven scalars describe the candidate: opening, ridge width and the fraction of it spanned by the finger, depth of engagement, and the heights of ridge and fingertips, the former also relative to the pile.
Three convolutional stages on the two crops and two fully connected layers that also take the scalars, 62{,}811 parameters in all, return the probabilities of three outcomes, averaged over four mirrored copies of the crops (test-time augmentation): the grasp succeeds, the pads close on a piece and lose it (a slip), or the gripper misses (by a collision or an empty grasp).
The planner can also use a reject option: it ends the episode when no grasp has a predicted success probability above 0.5.

\subsection{Inferring hidden parameters}
\label{sec:inference}

Two quantities that determine grasp success are not observable: the pad friction, which dust and moisture change from site to site (as in D20), and the true gripper pose, if the hand-eye calibration is in error (as in E20).
The planner infers both from its own grasps by Bayes' rule, building on online system identification~\cite{yu2017preparing} and touch-based localization~\cite{petrovskaya2011touch}.
It maintains a belief $b_t(\theta)$ over a hidden quantity $\theta$. Grasp $g_t$, planned on the height map $H_t$, yields an observation $z_t$, and $b_{t+1}(\theta) \propto
b_t(\theta)\, p(z_t \mid g_t, H_t, \theta)$.
For the friction, $\theta$ is the pad friction scale factor, one of nine values between 0.2 and 1, and $z_t$ is the observed outcome.
The network takes the factor as an eighth scalar input, so that its three probabilities are this likelihood, mixed with 5\% of a uniform distribution so that no single grasp rules
out a factor. Half of the prior mass lies on the nominal factor, and a candidate's prediction is its expectation under the belief, as  shown in Figure~\ref{fig:approach}c.

For the calibration, $\theta$ is the pose error of the robot frame, a translation on a 2~mm grid up to 12~mm in the plane and 10~mm in height and a yaw of up to 2$^\circ$ in steps of
0.5$^\circ$, and $z_t$ is the height at which the guarded approach stopped, or that it did not stop.
Under an error the fingers descend at a displaced position, where the height map gives the pile height. The likelihood is a Gaussian centered on that height, with a standard
deviation of 1.5~mm and a uniform outlier component for pieces that yield.
Commanded poses are corrected by the posterior mean. This needs no training and applies to any top-down grasp planner.
On a site (E20, X20) both beliefs are carried over from one pile to the next. By default TD-D+F infers the friction, and corrects its calibration by touch on E20 and X20.

\subsection{Training on simulated trials}
\label{sec:training}

The predictor is trained on the outcomes of simulated grasp trials, as in the oracle of Section~\ref{sec:execution}: on a development pile, twelve of the planner's candidates are
executed one after another, with the simulator state restored after each. One of them is then executed permanently, and the process repeats on the remaining pile.
The trials were collected in five rounds, the later ones guided by the predictor of earlier rounds, with domain randomization: the pad friction scaled by 0.15 to 1.2 in most scenes
and the depth noise by up to 2 in half of them.
This gave 868{,}372 labeled grasps from 150 development piles of each tier but CH10 and 150 on an uneven floor, and 174{,}721 from 600 others for validation.
The training data include the dusty pads of D20 and R20-like floors, but no compound piece (N20), no scanned stone (B20), no household object (CH10), no calibration error (E20), no
piece-specific friction (V20), and only one debris size, one stroke and at most twice the depth noise.

\section{Experiments}
\label{sec:experiments}

\subsection{Evaluation settings}
\label{sec:baselines}

\paragraph{Grasp planners.}
TD-D, TD-D+M and TD-D+F are compared with three planners that are used without training on debris.
\emph{TD-M} (top-down, masks) replaces the ridge detection of TD-D by ground-truth object masks: for each mask it keeps the grasps, in sixteen closing directions, where the object fits between the open fingers and both fingers can descend beside it far enough to engage its sides.
\emph{CGN} (Contact-GraspNet~\cite{sundermeyer2021contact}, an unofficial PyTorch reimplementation with the released weights, on one oblique view) and \emph{VGN}~\cite{breyer2021vgn} (official weights, six views fused over overlapping 30~cm volumes, detections shifted by the 6~mm offset measured on isolated cans) predict six-degree-of-freedom grasps and were trained in simulation on household objects for the gripper modeled here.
Both execute their highest-scoring grasp and approach fully open, as in~\cite{breyer2021vgn}, and their variants \emph{CGN+CF} and \emph{VGN+CF} first discard grasps whose open gripper intersects the observed points.
Where no grasp reaches the confidence threshold, they fall back to the best grasp below it instead of stopping, which adds 11 and 6 points to their clearance rates on debris.
VGN+CF is also adapted to debris: two hyperparameters of its planner are tuned on development scenes, and its network is fine-tuned on 772{,}895 simulated grasp trials on development piles.

\paragraph{Material recognition.}
CLIP ViT-H/14~\cite{radford2021clip} and SigLIP~2 So400m~\cite{tschannen2025siglip2}, which match a crop against four text prompts per class, and the generative Qwen3.5~\cite{qwenteam2026qwen35}, prompted to choose a class, are evaluated zero-shot.
As a few-shot baseline, a linear probe is fitted on frozen SigLIP~2 features of twenty labeled crops per class, averaged over five draws.

\subsection{Simulation}
\label{sec:results}

\begin{table*}[tb]
\centering
\caption{Clearance rate (\%) on the test scenes with two attempts per object.}
\label{tab:main}
\resizebox{\ifdim\width>\textwidth\textwidth\else\width\fi}{!}{\begin{tabular}{@{}lccccccccccccccc@{}}
\toprule
 & \multicolumn{3}{c}{Control tiers} & \multicolumn{4}{c}{Debris} & \multicolumn{4}{c}{Further sets} & \multicolumn{3}{c}{Debris, S10 to H30} & One attempt \\
\cmidrule(lr){2-4}\cmidrule(lr){5-8}\cmidrule(lr){9-12}\cmidrule(lr){13-15}\cmidrule(l){16-16}
Planner & C10 & CP10 & CH10 & S10 & P10 & P20 & H30 & N20 & B20 & R20 & D20 & Cleared & GSR & Att./cleared & Cleared \\
\midrule
Oracle, top-down grasps & 100 & 100 & 100 & 96 & 96 & 98 & 97 & 97 & 96 & 97 & 92 & 96.8 & -- & -- & -- \\
Oracle, tilted up to 60$^\circ$ & 100 & 100 & 100 & 98 & 98 & 99 & 98 & 99 & 99 & 99 & 97 & 98.3 & -- & -- & -- \\
Full-state planner & 100 & 100 & 99 & 90 & 89 & 90 & 83 & 88 & 86 & 91 & 76 & 87.8 & 54 & 1.81 & 80.0 \\
\midrule
TD-M (depth + masks) & 100 & 100 & 99 & 92 & 87 & 88 & 86 & 84 & 83 & 83 & 79 & 88.1 & 85 & 1.16 & 83.7 \\
TD-D (depth only) & 100 & 100 & 96 & 89 & 84 & 85 & 81 & 81 & 82 & 79 & 65 & 84.8 & 49 & 2.02 & 67.3 \\
TD-D+M (with memory) & 100 & 100 & 96 & 95 & 93 & 96 & 94 & 95 & 92 & 83 & 86 & 94.3 & 59 & 1.65 & 77.9 \\
\textbf{TD-D+F (with predictor)} & \textbf{100} & \textbf{100} & \textbf{98} & \textbf{95} & \textbf{95} & \textbf{97} & \textbf{96} & \textbf{96} & \textbf{95} & \textbf{95} & \textbf{91} & \textbf{95.6} & \textbf{66} & \textbf{1.51} & \textbf{93.2} \\
\quad with reject option & 100 & 100 & 97 & 93 & 89 & 90 & 91 & 91 & 88 & 88 & 80 & 90.9 & 98 & 1.01 & 90.6 \\
\midrule
CGN+CF & 100 & 100 & 84 & 64 & 70 & 56 & 47 & 62 & 51 & 49 & 37 & 59.4 & 32 & 3.11 & 44.3 \\
VGN+CF & 100 & 97 & 82 & 61 & 65 & 59 & 52 & 65 & 55 & 59 & 41 & 59.2 & 39 & 2.52 & 49.3 \\
\quad two hyperparameters tuned & 100 & 97 & 91 & 72 & 73 & 69 & 65 & 73 & 66 & 63 & 46 & 69.6 & 34 & 2.88 & 51.4 \\
\quad and fine-tuned on debris & 99 & 99 & 93 & 88 & 88 & 90 & 88 & 89 & 85 & 81 & 79 & 88.5 & 62 & 1.58 & 74.0 \\
\bottomrule
\end{tabular}
}
\end{table*}

\paragraph{Baselines.}
As shown in Table~\ref{tab:main}, every planner clears at least 97\% of the regular objects, and CGN+CF and VGN+CF clear 84\% and 82\% of the household objects.
Without the collision filter, their above-threshold grasps succeed about as often as published: 57\% for VGN on CH10 (59\% in~\cite{breyer2021vgn}) and 89\% for CGN on CP10 (90\% on a robot in~\cite{sundermeyer2021contact}).
On debris, TD-M clears 88\% and TD-D 85\%, but the learned planners only 59\%.
Most of their failed attempts (90\% and 55\%) are stopped by premature contact, 86\% and 88\% of them on the target piece itself, because approaching fully open leaves only a few millimeters beside a wide piece.
Tuning the two hyperparameters raises VGN+CF to 70\%, and fine-tuning to 88.5\%.
The geometric planners fail in opposite ways: 70\% of the episodes of TD-M end because no grasp passes its feasibility check, whereas 83\% of the failed attempts of TD-D target a piece it has already failed on.

The oracle clears 97\% of the debris with top-down grasps and 98\% with tilted approaches, so nearly every piece is graspable.
Full knowledge of the pile does not close the gap for a hand-crafted rule: the full-state planner executes the oracle grasp that a geometric rule ranks best and clears 88\%, and 86\% of its failed attempts are slips.

\begin{figure}[tb]
\centering
\includegraphics[width=0.86\columnwidth]{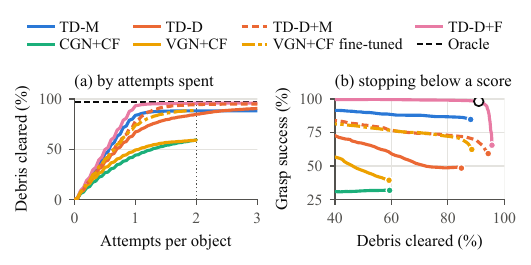}
\caption{Debris cleared vs. (a) attempts, (b) GSR.}
\label{fig:method}
\end{figure}

\paragraph{Proposed method.}
The memory raises the clearance rate of TD-D from 85\% to 94\%, and also helps CGN+CF ($+$7.3 points) and VGN+CF ($+$2.3).
The predictor raises it to 96\%: TD-D+F trails the top-down oracle by 1.1 points, and leads TD-M, which is given masks, by 7.5 points and the fine-tuned VGN+CF, which uses six views, by 7.2.
The gain is largest at small attempt budgets, as shown in Figure~\ref{fig:method}a: with one attempt per object, TD-D+F clears 93.2\% and no other planner more than 83.7\%.
Its GSR is only 66\%, because it spends the rest of its budget on the remaining pieces.
With the reject option, it ends its own episodes, clears 91\% of the debris, and 98\% of its grasps succeed.
As shown in Figure~\ref{fig:method}b, only TD-D+F can trade clearance rate for GSR in this way, because its probabilities are well calibrated: their expected calibration error is 1.7 points, against 13.4 for the fine-tuned VGN+CF.

The predictor generalizes to shapes absent from its training data: TD-D+F clears 96\% of N20 and 95\% of B20, one point less than the oracle, and on CH10 it is 4.7 points above the fine-tuned VGN+CF, whose network was originally trained on such objects.
Uneven floors, however, must be seen in training: a predictor trained only on flat floors clears 60\% of R20, less than TD-D (79\%), as it mistakes lumps of the floor for small pieces.

\begin{table}[tb]
\centering
\caption{TD-D+F with rejection: cleared / GSR (\%).}
\label{tab:friction}
\resizebox{\ifdim\width>\columnwidth\columnwidth\else\width\fi}{!}{\small\setlength{\tabcolsep}{4pt}%
\begin{tabular}{@{}lcccccc@{}}
\toprule
 & \multicolumn{4}{c}{Pad friction} & Calibration & Both \\
\cmidrule(lr){2-5}\cmidrule(lr){6-6}\cmidrule(l){7-7}
Hidden parameter & nominal & D20 & V20 & $\times$0.25 & E20 & X20 \\
\midrule
not inferred & 88 / 98 & 83 / 81 & 85 / 84 & 83 / 62 & 77 / 72 & 82 / 65 \\
inferred & 91 / 98 & 80 / 93 & 83 / 92 & 79 / 86 & 90 / 97 & 86 / 92 \\
given & 92 / 98 & 80 / 96 & 83 / 92 & 77 / 89 & 92 / 99 & 87 / 95 \\
\bottomrule
\end{tabular}
}
\end{table}

Table~\ref{tab:friction} shows that the inferences matter most with the reject option.
Without rejection, inferring the friction hardly changes the clearance rate (91\% of D20 with or without it), but it keeps the predictions reliable: with the friction scaled by 0.25, 86\% of the accepted grasps succeed, against 62\% for a predictor trained without the friction input.
On E20, touch-based calibration restores the clearance rate of TD-D+F without rejection from 93\% to 97\%, its value without the error, and leaves 2.3~mm of a median offset of 6.2~mm after a site's first pile.
On X20, where the four factors combine, TD-M, TD-D, VGN+CF and CGN+CF clear 71\%, 63\%, 48\% and 41\%, and TD-D+F 87\% without and 93\% with both inferences, as much as the top-down oracle.
With the reject option, 92\% of its accepted grasps then succeed, against 65\% without the inferences.
In an ablation with one attempt per object, where TD-D+F clears 93.2\%, the predictor still clears 85.9\% with only the seven scalars as input, against 67.3\% for TD-D.

\paragraph{Sensitivity analysis.}
Pad friction is the most influential contact parameter: scaled by 0.25, it makes a tenth of the debris ungraspable for the oracle and costs TD-D+F about as many points, but TD-D three times as many.
With debris a quarter smaller or larger, or a 60~mm stroke, none of which appears in the training data, TD-D+F stays within 4.6 points of the oracle.
Eleven further perturbations of the simulation change its clearance rate by at most 1.6 points.

\paragraph{Recognition and sorting.}
On the ten classes of CODD and of LCDW, the zero-shot models reach at most 55\% and 37\% accuracy.
On the six benchmark classes, SigLIP~2 classifies 77.5\% of single pieces, as seen after a lift, and 59.3\% of crops from piles, as seen before a lift (Qwen3.5: 66.4\%), and the linear probe 92\% and 74\%.
With these error rates, the lifts of TD-D+F, which a perfect classifier would sort at 99\% purity, give recoveries of 74\% and 64\% at purities of 77\% and 67\%, and with the probe 88\% and 71\% at 92\% and 74\%.
When the probe abstains below a top-two margin set for 75\% coverage, it recovers 66\% and 57\% at purities of 99\% and 84\%.

\subsection{Real world}
\label{sec:hardware}

\begin{table}[tb]
\centering
\caption{Real-robot results and simulated twin.}
\label{tab:arm}
\resizebox{\columnwidth}{!}{\begin{tabular}{@{}lcccccc@{}}
\toprule
 & \multicolumn{4}{c}{Arm} & \multicolumn{2}{c}{Twin (\%)} \\
\cmidrule(lr){2-5}\cmidrule(l){6-7}
 & Cleared & Success & Slips & Empty & Cleared & GSR \\
\midrule
TD-D & 41/42 & 41/45 & 1 & 3 & 99 & 95 \\
TD-D+M & 42/42 & 44/48 & 1 & 3 & 99 & 96 \\
TD-D+F, reject option & 41/42 & 42/46 & 2 & 2 & 98 & 98 \\
\midrule
Clusters of six & 54/54 & 52/53 & 0 & 1 & 99 & 97 \\
Heaps of eight & 70/72 & 75/86 & 4 & 7 & 99 & 96 \\
\midrule
All & 124/126 & 127/139 & 4 & 8 & 99 & 96 \\
\bottomrule
\end{tabular}
}
\end{table}

The planners were run without modification on a Franka Research~3 arm with a Franka Hand, as shown in Figure~\ref{fig:approach}.
A wrist-mounted depth camera (RealSense D415) views the 28~cm square workspace from one pose, 0.74~m above the board and 35$^\circ$ off its normal, which replaces the overhead camera of the simulation.
The hand opens only to its full width, so the planners planned for full opening.
Twelve real pieces (three timber offcuts, three plastic pipe sections and six concrete fragments) formed three clusters of 6, placed by hand, touching and partly overlapping, and three heaps of 8, tipped from a box.
Each pile was laid out once per planner: eighteen episodes with 126 pieces, executed and terminated as in the simulation.
A piece that fell back from the bin counts as cleared only if a later lift removed it.
A simulated twin with the same camera view, hand and similar heaps gives the expected performance.

As reported in Table~\ref{tab:arm}, the planners together cleared 124 of the 126 pieces with a GSR of 91\%: their clearance rate matches the twin, while their GSR is lower.
With 45 to 48 grasps per planner, the experiments cannot rank the planners.
TD-D+F never triggered its reject option: it predicted a GSR of 92\% and achieved 91\%.
Of the 12 failed grasps, 4 slipped and 8 were empty, all but one of them in the heaps.
The two pieces left are one that fell across the rim of the bin and one swept off by the camera cable.
From the color image before each grasp, zero-shot SigLIP~2 classified 82\% of the 124 lifted pieces correctly, whereas the linear probe fitted on public crops reached only 61\%, as the wrist camera's images have a blue cast.

\section{Limitations and conclusion}
\label{sec:conclusion}

\paragraph{Limitations.}
The simulated debris is rigid and sized for the gripper, with scanned shapes only in B20, and debris that crumbles or lies on loose rubble is not covered.
The gripper is free-floating, so reachability and arm collisions are not modeled, and friction is a single coefficient per material pair, to which the results are sensitive.
Recognition errors are drawn independently of the state of the pile, although a partially occluded object is harder to recognize.
CGN was run from an unofficial reimplementation.
The predictor is tested in the simulator it was trained in, with third-party shapes only in CH10 and B20, and the planner infers the translation and yaw of its frame, not roll or pitch.
The real-robot experiments are small, in one laboratory, and cannot validate the predictor.

\paragraph{Conclusion.}
DebrisBench showed that baselines which clear regular objects clear at most 88.1\% of the debris, and 69.6\% if trained on household objects, although most of what they leave is graspable.
It also supplied the remedy: simulated grasp trials on its piles take a learned planner to 88.5\% and a depth-only one to 95.6\%, give the latter a reject option and let it infer its pad friction.
Touch-based calibration corrects its gripper pose.
On a real arm, the proposed planners cleared 83 of 84 pieces, matching their simulated twin.
Material recognition remains the weaker component: a few labels from the same source make it usable on single pieces, but not on piles.
Code, scenes and predictor are available at \href{https://github.com/jiuyixu25/DebrisBench}{\texttt{github.com/jiuyixu25/DebrisBench}}.

\bibliography{refs}

\end{document}